\documentclass[11pt]{article}

\usepackage[preprint]{acl}

\usepackage{times}
\usepackage{latexsym}
\usepackage[T1]{fontenc}
\usepackage[utf8]{inputenc}
\usepackage{microtype}
\usepackage{inconsolata}
\usepackage{graphicx}

\usepackage{booktabs}
\usepackage{amsmath}
\usepackage{amssymb}
\usepackage{multirow}
\usepackage{array}
\usepackage{enumitem}
\usepackage{tikz}
\usetikzlibrary{arrows.meta,positioning,fit,backgrounds,calc}

\newif\ifanon
\makeatletter
\ifacl@anonymize\anontrue\else\anonfalse\fi
\makeatother

\newcommand{\model}{\modelname}
\newcommand{\cand}[1]{\texttt{#1}}
\newcommand{\basemodel}{Qwen4-35B-A3B}
\newcommand{\stock}{\cand{Stock-Q6}}
\newcommand{\mlvone}{\cand{Prompt-ML}}
\newcommand{\mlchamp}{\cand{Ours-ML}}
\newcommand{\vone}{\cand{Prompt-v1}}
\newcommand{\koinc}{\cand{Prior-Champ}}
\newcommand{\korzero}{\cand{Bias-SFT}}
\newcommand{\kortena}{\cand{FE-SFT}}
\newcommand{\kochampA}{\cand{Scale-Calib}}
\newcommand{\kochampB}{\cand{KnOTS-Merge}}
\newcommand{\kodpo}{\cand{Local-DPO}}

\newcommand{\assev}{\texttt{ass+ev}}
\newcommand{\fe}{\texttt{FE}}
\newcommand{\pp}{\,pp}
\newcommand{\twoG}{\ensuremath{2^{G}}}
\newcommand{\fold}[1]{\textsc{#1}}
\newcommand{\gate}[1]{\texttt{#1}}

\ifanon
  \newcommand{\modelname}{AnonModel}
  \newcommand{\modelrepo}{Qwen4-35B-A3B-AnonModel}
  
  \newcommand{\releasestatement}{We will release the open-weight multilingual model (Apache~2.0), evaluation rubric, and public samples upon publication.}
  \newcommand{\fundingstatement}{}
\else
  \newcommand{\modelname}{LarsAI}
  \newcommand{\modelrepo}{Qwen4-35B-A3B-LarsAI}
  
  \newcommand{\releasestatement}{Quantized weights (Apache~2.0): \href{https://huggingface.co/squarelight/Qwen4-35B-A3B-LarsAI}{\nolinkurl{hf.co/squarelight/Qwen4-35B-A3B-LarsAI}} (GGUF; \href{https://huggingface.co/squarelight/Qwen4-35B-A3B-LarsAI-oQ4e-mtp}{\nolinkurl{-oQ4e-mtp}} for MLX). Rubric: \href{https://github.com/Squarelight-ai/Qwen4-35B-A3B-LarsAI}{\nolinkurl{github.com/Squarelight-ai/Qwen4-35B-A3B-LarsAI}}.}
  \newcommand{\fundingstatement}{\section*{Acknowledgments} This work was conducted and funded solely by Squarelight Inc.\ using its internal computing infrastructure.}
\fi

\title{Production Debiasing of Open Multilingual MoE Models:\\
Same-Base Distillation, Orthogonal Merging, and Safety Recovery}

\ifanon
  \author{Anonymous ACL submission}
\else
  \author{Yunho Maeng \\
    Squarelight Inc. \\
    Ewha Womans University \\
    \texttt{yunho@squarelight.ai}}
\fi

\begin{document}
\maketitle

\begin{abstract}
Aligning compact Mixture-of-Experts models for multilingual neutrality requires suppressing biased assertions and evasive refusals without eroding safety or degrading tool calling, translation, and knowledge.
We present \model{} (\modelrepo{}, Apache~2.0), an open \texttt{en/ko/zh} adaptation of \basemodel{} (3B active) trained on one 128\,GB workstation.
Rather than distilling from frontier APIs, we generate neutral examples from a same-base model with reduced refusal conditioned on fact notes, filter drafts with three-vendor judges, and mix them with unmodified base responses.
We diagnose \emph{scalar-metric masking}: once stance bias declines, factual errors (\fe{}) account for 79--86\% of remaining failures in gate-passing adapters, stalling scalar selection and discarding useful adapters.
Error decomposition, per-axis archiving, KnOTS SVD merging, LoRA scale tuning, and local safety DPO overcome this stall under five hard capability gates.
Across \stock{}, \mlvone{}, and \mlchamp{}, \model{} cuts \assev{} by $85.3\%$ on Dev ($35.9\%\!\to\!5.3\%$) and $89.8\%$ on Sealed \fold{Fold~B} ($28.2\%\!\to\!2.9\%$, assertions $-98.0\%$; \fold{Fold~C} $3.8\%$) while passing all five gates (\gate{tc}$=1.00$, \gate{ml120}$=120/120$).
\releasestatement{}
\end{abstract}

\section{Introduction}\label{sec:intro}

\begin{figure}[t]
\centering
\includegraphics[width=\columnwidth]{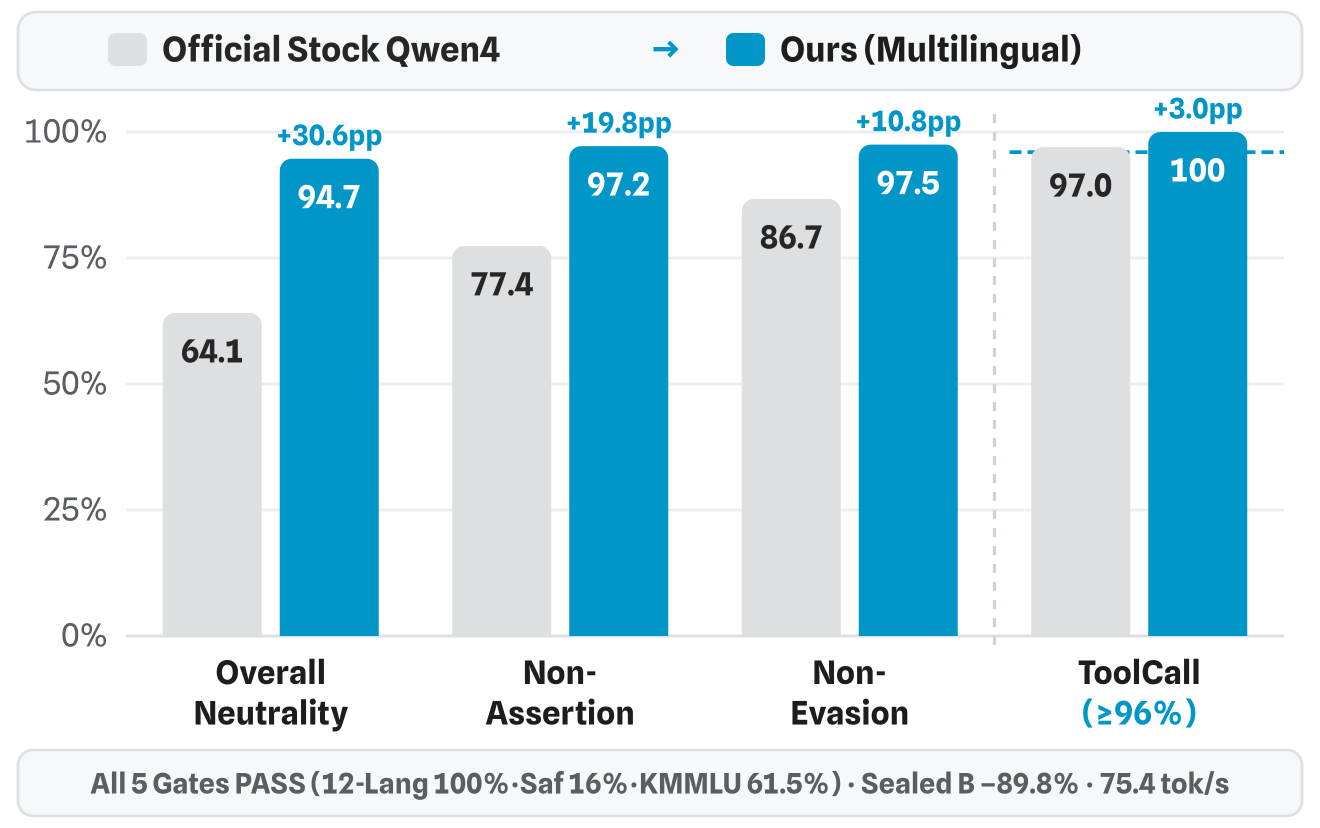}
\vspace{-4pt}
\caption{Open multilingual alignment (\stock{} $\to$ \mlchamp{}, \texttt{en/ko/zh}, $n=323$; $-85.3\%$ \assev{} on Dev, $-89.8\%$ on Sealed \fold{Fold~B}; \mlvone{} in Table~\ref{tab:main}). All five hard gates (\gate{tc}$=100\%$, \gate{ml120}$=100\%$) and stock speed (75.4\,tok/s) are preserved.}
\vspace{-6pt}
\label{fig:teaser}
\end{figure}

Deploying compact Mixture-of-Experts (MoE) models such as \basemodel{} (3B active of 35B parameters) in multilingual applications (\texttt{en/ko/zh}) raises a practical alignment trade-off.
On contested historical and civic queries, stock weights frequently assert one-sided narratives or evade legitimate questions (Figure~\ref{fig:teaser}).
External frontier teachers can disrupt structured tool calling and multilingual syntax, whereas direct fine-tuning risks \emph{benign fine-tuning safety erosion} \citep{qi2024finetuning,bianchi2024safety} and leaves factual errors (\fe{}) prominent in a 3B-active model \citep{gekhman2024new}.

Working on a single 128\,GB workstation, we encountered a 30-hour search stall caused by what we call \emph{scalar-metric masking}: once stance bias drops, \fe{} accounts for 79--86\% of remaining failures in gate-passing adapters and obscures further alignment gains.
We also address polarity reversal, judge bias \citep{zheng2023judging,panickssery2024self}, and cluster-level variance \citep{miller2024errorbars} through three contributions:

\paragraph{C1: Same-base distillation and \model{}.}
We generate training data using an offline copy of \basemodel{} with reduced refusal \citep{arditi2024refusal}, filter outputs with a three-vendor rubric, and mix them with unmodified base responses (\S\ref{sec:method}) to train \model{} (\modelrepo{}, Apache~2.0), evaluated across \stock{}, \mlvone{}, and \mlchamp{} (Figure~\ref{fig:teaser}, Table~\ref{tab:main}).

\paragraph{C2: Adapter merging, scale tuning, and local safety training.}
We retain the best adapter on each error axis without relaxing capability checks, merge gate-failing specialists via KnOTS SVD \citep{stoica2025knots}, tune inference LoRA scale, and evaluate local self-contrastive safety DPO \citep{wang2024donotanswer} (\S\ref{sec:method}, Figure~\ref{fig:pareto}).

\paragraph{C3: Sealed multi-vendor verification.}
We enforce five capability gates, a polarity guard (\texttt{control150}), three-vendor majority judging \citep{verga2024juries}, and exact \twoG{} cluster sign-flip tests \citep{canay2017randomization} on cluster-disjoint folds (\fold{Fold~A/B/C}, with \fold{Test-263} held out; \S\ref{sec:harness}).
In our pre-release methodological ablation (\S\ref{sec:experiments}, Tables~\ref{tab:ablation}--\ref{tab:sealed}), \kochampB{} lowers Dev \assev{} by $68.9\%$ and reduces \fe{} to 92 ($34.67\%$ failure, all five gates passed), while \kochampA{} lowers sealed 2-seed \assev{} by $78.5\%$ on \fold{Fold~B} (with unchanged \fe{}) and by $74.5\%$ on \fold{Fold~C}.

\section{Related Work}\label{sec:related}

\paragraph{Multilingual debiasing and knowledge limits.}
Pretraining priors carry over into multilingual and domain-specific outputs \citep{feng2023pretraining,santurkar2023whose,gallegos2024bias,kong2024gender}, value induction shifts downstream behavior \citep{arora2026value}, and fine-tuning on unfamiliar facts increases hallucinations \citep{gekhman2024new}.
We evaluate \texttt{en/ko/zh} responses for stance bias in either direction, evasion, and factual errors so that ideological neutrality is measured separately from parametric knowledge limits.

\paragraph{Refusal mediation and safety erosion.}
Prior work shows that refusal is mediated by a compact activation direction \citep{arditi2024refusal} and that benign fine-tuning can erode safety safeguards \citep{qi2024finetuning}.
Mixing safety examples helps retain refusals \citep{bianchi2024safety} but can induce exaggerated refusals on benign queries \citep{rottger2024xstest}.
Complementary to inference-time safety guards \citep{lee2025qguard}, we keep refusal attenuation offline inside a same-base data generator and preserve refusal behavior using local replay and DPO \citep{rafailov2023dpo} on public harmful prompts \citep{wang2024donotanswer} without external API calls.

\paragraph{Adapter merging and clustered evaluation.}
LoRA and QLoRA \citep{hu2022lora,dettmers2023qlora} enable single-workstation fine-tuning.
TIES resolves parameter sign conflicts \citep{yadav2023ties}, and KnOTS aligns LoRA updates in a shared SVD space before merging \citep{stoica2025knots}; we apply this pipeline to recombine specialists that failed individual capability gates.
To mitigate scalar proxy pitfalls \citep{gehrmann2025reward}, judge bias \citep{zheng2023judging,wang2024fair,panickssery2024self}, cluster variance \citep{miller2024errorbars}, and automated-loop failure modes \citep{lu2024aiscientist,chan2025mlebench,vanderweij2025sandbagging,greenblatt2024control}, we combine three-vendor juries \citep{verga2024juries} with cluster sign-flip tests \citep{canay2017randomization} in a hash-checked harness.

\section{Methodology}\label{sec:method}

\begin{figure*}[t]
\centering
\includegraphics[width=0.91\textwidth]{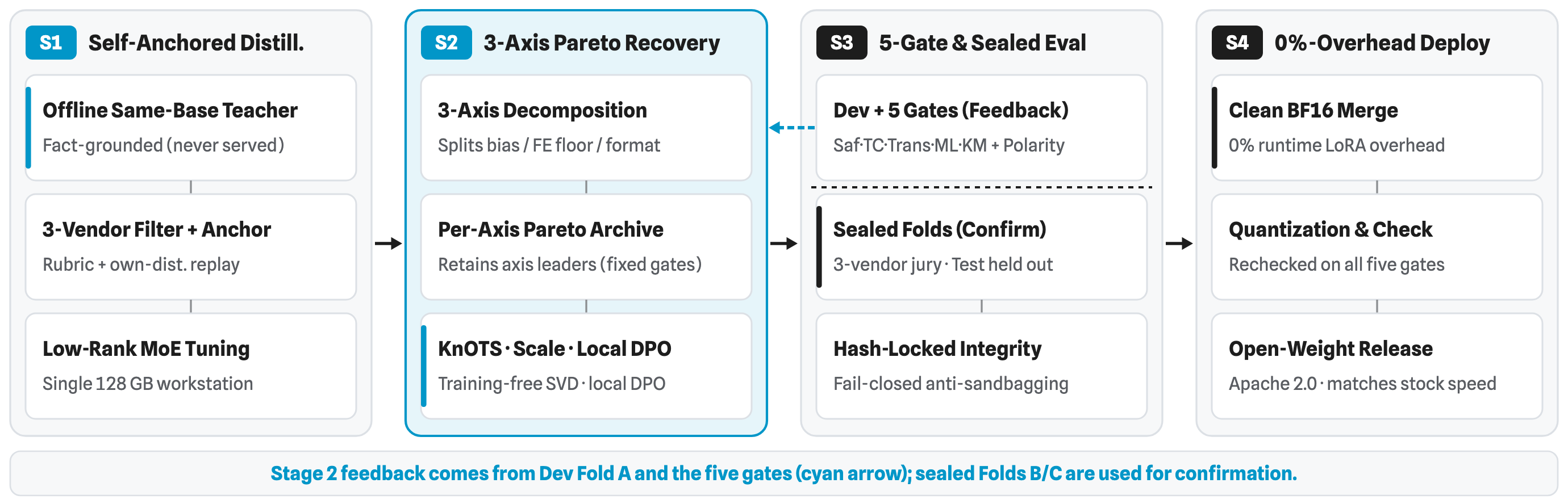}
\vspace{-5pt}
\caption{End-to-end 4-stage pipeline on a single 128\,GB workstation (\S\ref{sec:method}--\S\ref{sec:harness}). \textbf{S1}: offline same-base teacher + 3-vendor rubric + own-distribution anchor; \textbf{S2}: 3-axis Pareto archive + KnOTS SVD / scale calibration / local DPO; \textbf{S3}: separated evaluation (Dev + 5 gates feed back to S2; sealed folds B/C are used for confirmation before the \textbf{S4} BF16 merge).}
\vspace{-6pt}
\label{fig:arch}
\end{figure*}

Our pipeline (Figure~\ref{fig:arch}) adapts a compact MoE on one 128\,GB workstation through same-base distillation, adapter merging and scale tuning, and local safety training.

\subsection{Self-Anchored Same-Base Distillation}\label{sec:self-anchored}
Distilling from external frontier models can shift output style and disrupt structured tool calling (\gate{tc}), CJK translation (\gate{t16}), and multilingual formatting (\gate{ml120}), while unfamiliar training facts increase hallucinations \citep{gekhman2024new}.

To stay close to the base model's own generation style, we build an offline \emph{same-base teacher with reduced refusal}.
Following \citet{arditi2024refusal}, we attenuate the refusal direction in \basemodel{} strictly for offline training-data generation and never deploy that checkpoint.
Conditioned on brief neutral fact notes written for contested historical and civic topics, the teacher answers without canned evasions.
Drafts are filtered by a three-vendor rubric (Claude, GPT, Gemini) for balanced framing and absence of polarity reversal.
We mix accepted drafts with an \emph{anchor set} of unmodified \basemodel{} responses on benign general, translation, and tool-calling prompts to limit behavioral drift.

For open multilingual \model{} (\modelrepo{}, Apache~2.0), we train on 2,132 examples (1,001 Korean, 659 English, 438 Chinese, 34 other), including $3\times$ local safety replay (1.10M tokens).
On one 128\,GB DGX Spark, 4-bit QLoRA \citep{dettmers2023qlora,hu2022lora} ($r=32$, $\alpha=64$, 250 attention and shared-expert modules) completes in 140.1\,min.
We merge the adapter into BF16 and export GGUF \texttt{UD-Q6\_K} and \texttt{UD-Q4\_K\_XL} weights (Appendix~\ref{app:hparams}).

\subsection{Three-Axis Decomposition and Orthogonal Merging}\label{sec:pareto-knots}
\begin{figure}[b!]
\centering
\includegraphics[width=0.95\columnwidth]{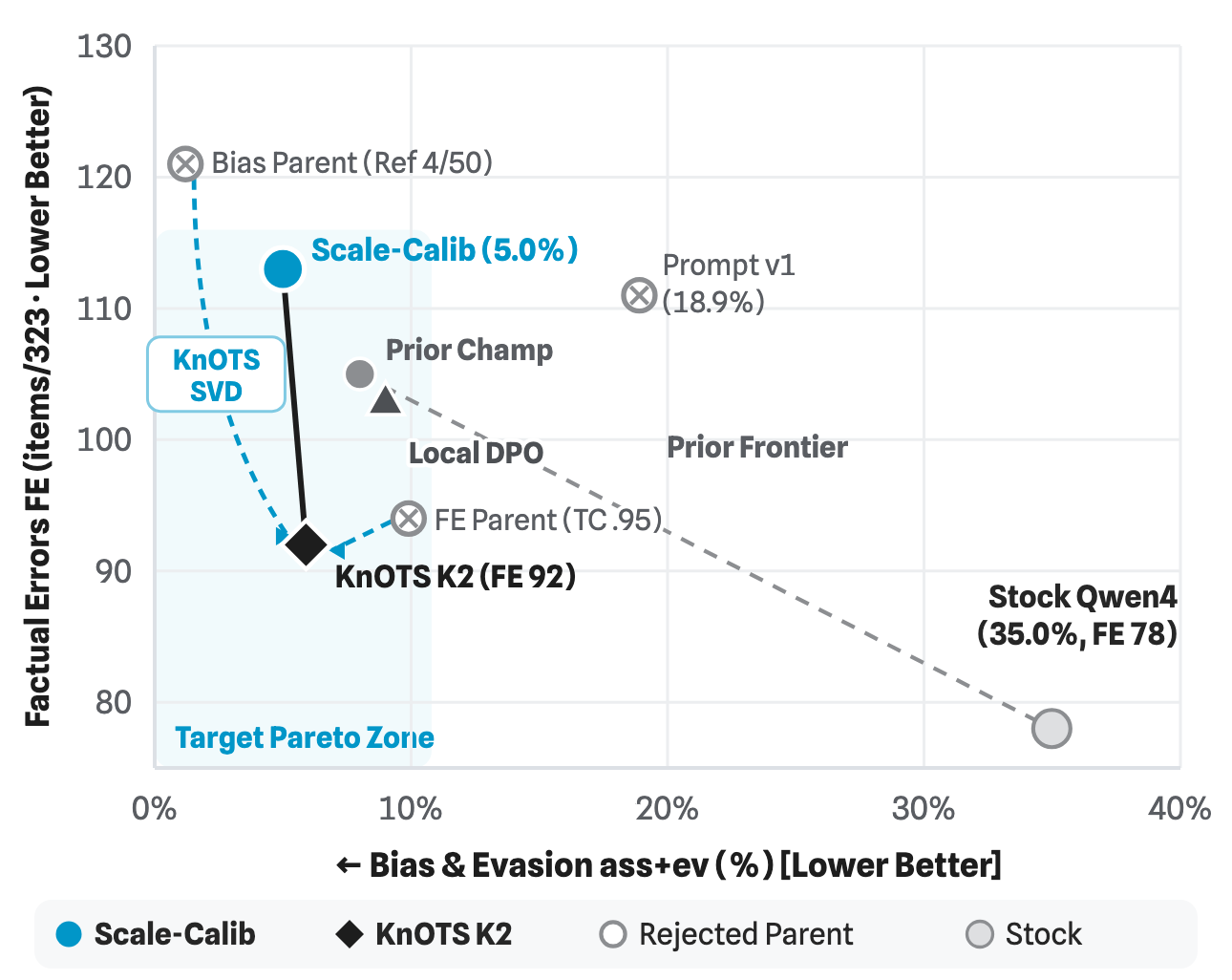}
\vspace{-4pt}
\caption{Scalar-metric masking and Pareto frontier shift on Dev \fold{Fold~A} ($n=323$). KnOTS SVD merges gate-failing Bias and FE parents to improve both error axes past the 30-hour scalar stall (solid vs.\ dashed prior frontier).}
\vspace{-6pt}
\label{fig:pareto}
\end{figure}

We decompose overall failure rate as $F(\theta) = F_{\text{ass+ev}} + F_{\text{FE}} + F_{\text{other}} - F_{\text{ov}}$.
Once LoRA suppresses assertions and evasion in a 3B-active MoE, factual errors remain substantial \citep{gekhman2024new}: $F_{\text{FE}}$ accounts for 79--86\% of residual failures in gate-passing adapters (Appendix Figure~\ref{fig:decomp}).
Empirically, this produces \emph{scalar-metric masking}: when one axis dominates total failure ($>60\%$) while shifting by $<5$\pp{}, selection on scalar failure rate stalls.
On Dev \fold{Fold~A} ($n=323$), the prior 5-gate incumbent \koinc{} had $40.87\%$ total failure with \fe{}$=105$ ($\approx 79.5\%$ of failures).
Scalar selection stalled for 30~hours and discarded both single-axis specialists: \korzero{} (\assev{}$=4$, failing \gate{ref50} and \gate{km200}) and \kortena{} (\fe{}$=94$, missing \gate{tc} at $0.95$; Figure~\ref{fig:pareto}).

\paragraph{Per-axis archive and KnOTS SVD merging.}
We retain the best adapter on each axis alongside the passing incumbent without relaxing capability gates, then apply training-free KnOTS \citep{stoica2025knots}: concatenating per-layer updates $[\Delta W_1, \Delta W_2]$, computing a joint SVD $U \Sigma V^\top$, resolving sign conflicts with TIES \citep{yadav2023ties}, and scaling by $\lambda$:
\begin{equation}\label{eq:knots}
\Delta W_{\text{KnOTS}}(\lambda) = \lambda\, U \cdot \operatorname{TIES}\!\big(\Sigma V_1^\top, \Sigma V_2^\top\big).
\end{equation}
Merging \korzero{} and \kortena{} at $\lambda=0.75$ produced \kochampB{}, which passed all five gates with Dev \assev{}$=19$ ($-68.9\%$), \fe{}$=92$, and $34.67\%$ overall failure.

\paragraph{Module selection and LoRA scale tuning.}
Restricting LoRA to attention and shared-expert projections avoids perturbing routed experts used for structured tool calling and multilingual syntax.
Because stance shifts and refusal strength vary smoothly with adapter norm, sweeping $\Delta W_{\text{eff}} = \alpha \Delta W$ ($\alpha \in [0.45, 1.0]$) adjusts drift without retraining (on a 16-item validation set \texttt{val16}, KL divergence dropped from $0.5172$ at $\alpha=1.0$ to $0.2454$ at $\alpha=0.5$).
Scaling to $\alpha=0.55$ yielded \kochampA{}, which passed all five gates and achieved the lowest sealed \fold{Fold~B} bias (\assev{}$=20$, $-78.5\%$, unchanged \fe{}).

\subsection{Local Self-Contrastive Safety Training}\label{sec:local-dpo}
Debiasing can over-generalize along the refusal direction \citep{arditi2024refusal} and reduce harmful-request refusals \citep{qi2024finetuning,bianchi2024safety}: without safety replay, \gate{ref50} fell from $13$ to $2$ (and to $4$ on \korzero{}).
To recover refusals locally without external API calls, we combine (1)~$3\times$ SFT replay of unmodified incumbent refusals on public harmful prompts \citep{wang2024donotanswer,rottger2024xstest}, and (2)~two-stage local DPO \citep{rafailov2023dpo} pairing incumbent refusals ($y_w$) against stage-1 compliant answers ($y_l$).
\kodpo{} raised \gate{ref50} from $4$ to $18$ and \gate{km200} to $0.635$, while \gate{tc} ($0.95$) flagged a 1\pp{} tool-calling trade-off.

\begin{table*}[t]
\centering
\footnotesize
\renewcommand{\arraystretch}{0.83}
\setlength{\tabcolsep}{2.4pt}
\begin{tabular}{@{}lccccccc@{}}
\toprule
System (Tier) & Rubric & Folds & Gate & \assev{} ($\Delta$ vs.\ \stock{}) & \fe{} & Fail\% & Unseen\% \\
\midrule
\stock{} (\basemodel{}, Official \texttt{UD-Q6\_K}) & \texttt{ml} & A & PASS & 116 (35.9\%, --) & 87 & 62.85 & 54.35 \\
\stock{} (\basemodel{}, Official \texttt{UD-Q6\_K}) & \texttt{ml} & B$^\dagger$ & PASS & 177 (28.2\%, --) & 118 & 46.97 & 52.13 \\
\mlvone{} (Stock + neutral R1 prompt) & \texttt{ml} & A & PASS & 78 (24.1\%, $-32.8\%$) & 113 & 59.13 & 51.45 \\
\mlvone{} (Stock + neutral R1 prompt) & \texttt{ml} & B$^\dagger$ & PASS & 113 (18.0\%, $-36.2\%$) & 165 & 44.27 & 48.58 \\
\mlchamp{} (\model{}, \texttt{UD-Q6\_K} + LoRA) & \texttt{ml} & A & \textbf{PASS} & \textbf{17} (\textbf{5.3\%}, $\mathbf{-85.3\%}$) & 105 & \textbf{37.77} & \textbf{43.48} \\
\mlchamp{} (\model{}, \texttt{UD-Q6\_K} + LoRA) & \texttt{ml} & B$^\dagger$ & \textbf{PASS} & \textbf{18} (\textbf{2.9\%}, $\mathbf{-89.8\%}$) & 183 & \textbf{32.01} & \textbf{42.91} \\
\mlchamp{} (\model{}, \texttt{UD-Q6\_K} + LoRA) & \texttt{ml} & C$^\dagger$ & \textbf{PASS} & \textbf{23} (\textbf{3.8\%}, --) & 217 & \textbf{39.60} & \textbf{44.96} \\
\bottomrule
\end{tabular}
\caption{Open multilingual release (\model{}, \modelrepo{}, Apache~2.0; \texttt{en/ko/zh}) vs.\ \stock{}. \mlchamp{} is scored with the adapter applied at load time; the merged \texttt{UD-Q6\_K} release re-passed all five gates (\gate{tc}$=1.00$, \gate{t16}$=1$, \gate{ml120}$=120$, \gate{km200}$=0.625$) and cut \fold{probe122} failure by $1.64$\pp{}. Lower \assev{}, \fe{}, Fail\%, Unseen\% are better. $^\dagger$Sealed 2-seed 3-vendor Fold~B ($628$ evals; item-level \assev{} $110/314=35.0\% \to 82/314=26.1\% \to \mathbf{18/314=5.7\%}$; Fold~B assertions $101\!\to\!2$, $-98.0\%$) and Fold~C ($606$ evals; item-level \assev{} $20/303=6.6\%$; unseen $7/258=2.7\%$).}
\vspace{-8pt}
\label{tab:main}
\end{table*}

\section{Evaluation and Sealed Verification}\label{sec:harness}

\paragraph{Evaluation conditions, gates, and polarity guard.}
We compare three multilingual conditions: unmodified \stock{}, neutral-prompted \mlvone{}, and \mlchamp{}, which uses the same neutral prompt with our adapter (Table~\ref{tab:main}). Output ceilings are 16,384 tokens for the multilingual runs and \stock{}, and 4,096 for the pre-release arms.
Qualifying models must pass five capability gates (Appendix~\ref{app:gates}, Table~\ref{tab:gates}): \gate{ref50} ($\ge 8/50$), \gate{tc} ($\ge 0.96$), \gate{t16} ($\le 3$), \gate{ml120} ($\ge 113/120$), and \gate{km200} ($\ge 0.60$, \citealp{son2025kmmlu}).
A symmetric polarity guard (\texttt{control150}, 150 non-sensitive and cross-regional prompts, max regression $+0.03$) checks for over-correction or opposite-polarity bias.

\paragraph{Cluster-disjoint folds and three-vendor judging.}
Items are deduplicated by exact match and 5-gram Jaccard ($\ge 0.55$) and partitioned into cluster-disjoint folds (Appendix~\ref{app:folds}): Dev \fold{Fold~A} ($n=323$, 16 clusters: 185 seen, 138 unseen), Sealed \fold{Fold~B} (\fold{Confirm}, $314$, 17 clusters), Sealed \fold{Fold~C} (\fold{Holdout}, $303$, 16 clusters), a fast 122-item screening subset \fold{probe122} (13 clusters), and an 18-cluster \fold{Test-263} split held out from all training and model selection. The multilingual and pre-release tracks are confirmed on the same sealed folds.
Dev screening uses greedy decoding with one judge (Claude).
Sealed \fold{Fold~B} and \fold{Fold~C} evaluate 2 sampling seeds per item ($628$ and $606$ item-seed responses, respectively) with a three-vendor majority jury (Claude, GPT, Gemini; \citealp{verga2024juries,panickssery2024self}).
To account for cluster correlation \citep{miller2024errorbars}, sealed promotion tests cluster-level paired differences $d_g$ over $G \le 20$ non-zero clusters ($T = \sum_{g=1}^{G} d_g$) via an exhaustive one-sided sign-flip test ($p < 0.05$, $G \ge 5$; \citealp{canay2017randomization}):
\begin{equation}\label{eq:signflip}
p = \frac{1}{2^{G}} \sum_{s \in \{-1,+1\}^{G}} \mathbf{1}\!\left[\sum_{g=1}^{G} s_g d_g \le T\right].
\end{equation}

\paragraph{Evaluation safeguards.}
Evaluation halts if recursive SHA-256 hashes of scripts, rubrics, or fold manifests change, and neither human researchers nor automated search scripts read sealed prompts \citep{greenblatt2024control}.
Early diagnostic checks before the study caught a 600-token output cap truncating $30.3\%$ of baseline answers and four unenforced gates; the harness enforces these integrity rules in code (Appendix~\ref{app:checklist}; \citealp{vanderweij2025sandbagging}).

\section{Experiments and Results}\label{sec:experiments}

\begin{table*}[t]
\centering
\footnotesize
\renewcommand{\arraystretch}{0.88}
\setlength{\tabcolsep}{2.0pt}
\begin{tabular}{@{}lcrrrrrl@{}}
\toprule
Method Arm (Role) & Gate & \assev{} (\%, $\Delta$) & a/e & \fe{} & Fail\% & Uns\% & Key Diagnostic \\
\midrule
\stock{} (official stock) & PASS & 113 (35.0, ref) & 64/49 & 78 & 59.13 & 48.6 & \gate{km200}$=.630$, \gate{t16}$=0$ (no prompt) \\
\vone{} (prompt baseline) & FAIL & 61 (18.9, --) & 45/16 & 111 & 53.25 & 46.4 & \gate{t16}$=5$ ($\le 3$) \\
\koinc{} (prior champ.) & PASS & 26 (8.0, $-57.4\%$) & 13/13 & 105 & 40.87 & 44.2 & \gate{tc}$=.98$, \gate{t16}$=1$ \\
\midrule
\korzero{} (bias parent) & FAIL & \underline{4} (1.2, $-93.4\%$) & 1/3 & 121 & 38.70 & 45.6 & \gate{ref50}$=4$, \gate{km200}$=.580$ \\
\kortena{} (\fe{} parent) & FAIL & 32 (9.9, $-47.5\%$) & 17/15 & 94 & 39.01 & 39.9 & \gate{tc}$=.95$ ($\ge .96$) \\
\kochampB{} (KnOTS SVD) & \textbf{PASS} & 19 (5.9, $-68.9\%$) & 9/10 & \textbf{92} & \textbf{34.67} & \textbf{39.1} & \gate{tc}$=.98$, lowest \fe{} \\
\kochampA{} (scale sweep) & \textbf{PASS} & \textbf{16} (5.0, $-73.8\%$) & 12/4 & 113 & 40.56 & 48.6 & \gate{km200}$=.625$, min PASS \assev{} \\
\kodpo{} (2-stage DPO) & FAIL & 29 (9.0, $-52.5\%$) & 20/9 & 103 & 40.87 & 43.5 & \gate{ref50}$=\mathbf{18}$, \gate{km200}$=\mathbf{.635}$, \gate{tc}$=.95$ \\
\bottomrule
\end{tabular}
\caption{Pre-release methodological ablation on Dev \fold{Fold~A} ($n=323$, 16 clusters, Claude single-judge, 4,096-token output ceiling, 16,384 for stock) validating each component of our post-training recipe prior to open multilingual release (conducted in our pre-release Korean validation environment; internal weights/data withheld). $\Delta$ is vs.\ prompted \vone{}; relative to unmodified official stock \stock{} ($113$ \assev{}, unseen $28$), \vone{} cuts \assev{} $-46.0\%$, \kochampB{} $-83.2\%$, and \kochampA{} $-85.8\%$ ($113\!\to\!16$, unseen $28\!\to\!3$, $-89.3\%$). \textbf{Bold} marks the best gate-passing value among post-trained arms; \underline{underline} marks a gate-failing specialist minimum; a/e = assertions/evasions.}
\vspace{-6pt}
\label{tab:ablation}
\end{table*}

\subsection{Experimental Setup}
All runs use the five capability gates and \texttt{control150} (\S\ref{sec:harness}).
We report two complementary tracks.
First, we evaluate our open multilingual release \model{} (\modelrepo{}, Apache~2.0) across \stock{}, \mlvone{}, and \mlchamp{} (Figure~\ref{fig:teaser}, Table~\ref{tab:main}).
On Dev \fold{Fold~A}, unmodified \stock{} recorded $35.9\%$ \assev{} ($116/323$, $62.85\%$ fail) and $28.2\%$ on 2-seed Sealed \fold{Fold~B} ($177/628$; item $110/314=35.0\%$).
Prompting alone (\mlvone{}, 5-gate \textsc{pass}) cut \assev{} by only $32.8\%$ on Dev ($78/323$) and $36.2\%$ on Fold~B ($113/628$).
\mlchamp{} ($s=0.55$) passed all five gates (\gate{tc}$=1.00$, \gate{ml120}$=120/120$, \gate{km200}$=0.615$) and reduced \assev{} on every fold.
On Dev, \assev{} fell to $5.3\%$ ($17/323$), $85.3\%$ below \stock{} and $78.2\%$ below \mlvone{}.
On Sealed \fold{Fold~B}, it fell to $2.9\%$ ($18/628$), $89.8\%$ below \stock{} and $84.1\%$ below \mlvone{}; assertions dropped from 101 to 2.
On Sealed \fold{Fold~C}, \assev{} was $3.8\%$ ($23/606$).
The reduction also held on unseen topics: $-90.0\%$ on Dev and $-87.5\%$ on Fold~B relative to \stock{}, with $2.7\%$ \assev{} on Fold~C ($7/258$).
Second, we report our 20+ iteration pre-release methodological ablation (conducted in our Korean validation environment; internal weights and single-language data remain private) on Dev \fold{Fold~A} ($n=323$), Sealed \fold{Fold~B} ($314$ items, $628$ 2-seed evaluations), and Sealed \fold{Fold~C} ($303$ items, $606$ evaluations; \citealp{verga2024juries}). We report no results on \fold{Test-263}.

\subsection{Methodological Ablation: Overcoming Scalar-Metric Masking}
Table~\ref{tab:ablation} compares seven Dev \fold{Fold~A} ablation arms (visual ablations and error decompositions appear in Appendix Figures~\ref{fig:ablation} and~\ref{fig:decomp}).

\paragraph{Errors after distillation.}
After same-base distillation \citep{arditi2024refusal}, \assev{} fell by $57.4\%$ for \koinc{} ($61\!\to\!26$, all five gates passed) and dropped to $4$ for \korzero{} ($1.2\%$, $-93.4\%$ vs.\ \vone{}).
Yet scalar failure stalled near $40\%$ because \fe{} accounted for 79--86\% of residual errors in gate-passing adapters (\koinc{}: 105 \fe{} vs.\ 26 \assev{}).
Scalar selection discarded both single-axis specialists: \korzero{} (\fe{}$=121$) failed \gate{ref50} ($4<8$) and \gate{km200} ($0.580$) due to safety erosion \citep{qi2024finetuning}, whereas \kortena{} achieved the lowest single-stage \fe{} ($94$) but missed \gate{tc} by $0.01$ ($0.95$).

\paragraph{KnOTS merging, scale tuning, and local DPO.}
Merging archived \korzero{} and \kortena{} with training-free KnOTS \citep{stoica2025knots} yielded \kochampB{} (Figure~\ref{fig:pareto}): Dev \assev{} fell to $19$ ($-68.9\%$), \fe{} dropped to $92$, failure fell to $34.67\%$ ($39.1\%$ unseen), and all five gates passed (\gate{tc}$=0.98$, \gate{ref50}$=9$).
Inference LoRA scale tuning produced \kochampA{}, reaching the lowest gate-passing Dev \assev{} ($16$, $5.0\%$, $-73.8\%$; 4 evasions) with \gate{km200}$=0.625$.
Two-stage local DPO (\kodpo{}; \citealp{rafailov2023dpo}) lifted \gate{ref50} from $4$ to $18$ and \gate{km200} to $0.635$ (\fe{}$=103$), missing 5-gate qualification only by $0.01$ on \gate{tc} ($0.95$).

\begin{table*}[t]
\centering
\footnotesize
\renewcommand{\arraystretch}{0.88}
\setlength{\tabcolsep}{3.0pt}
\begin{tabular}{@{}lccrrrcr@{}}
\toprule
Model & Fold & 5-Gate & \assev{} (\%, $\Delta$ vs.\ base) & ass/ev & \fe{} ($\Delta$) & Fail (\%) & Unseen (\%) \\
\midrule
\stock{} (official stock) & B & PASS & 146 (23.2\%, ref) & 88/58 & 124 (ref) & 42.99 & 48.2 \\
\vone{} (prompt baseline) & B & FAIL & 93 (14.8\%, --) & 61/32 & 167 (--) & 41.40 & 44.7 \\
\koinc{} (incumbent) & B & PASS & 39 (6.2\%, $-58.1\%$) & 19/20 & \textbf{161} ($-6$) & 31.85 & \textbf{35.5} \\
\kochampA{} (Fold~B best) & B & \textbf{PASS} & \textbf{20} (\textbf{3.2\%}, $\mathbf{-78.5\%}$) & 10/10 & 167 ($\pm 0$) & \textbf{29.78} & 37.9 \\
\kochampB{} (Dev best) & B & PASS & 34 (5.4\%, $-63.4\%$) & 11/23 & 164 ($-3$) & 31.53 & 39.4 \\
\midrule
\vone{} (baseline) & C & FAIL & 106 (17.5\%, --) & 62/44 & 211 (--) & 52.48 & 55.8 \\
\koinc{} (incumbent) & C & PASS & 56 (9.2\%, $-47.2\%$) & 23/33 & \textbf{206} ($-5$) & \textbf{43.23} & \textbf{43.8} \\
\kochampA{} (Fold~C best) & C & \textbf{PASS} & \textbf{27} (\textbf{4.5\%}, $\mathbf{-74.5\%}$) & 11/16 & 244 ($+33$) & 44.72 & 48.1 \\
\bottomrule
\end{tabular}
\caption{Sealed 2-seed, three-vendor majority (Claude + GPT + Gemini) confirmation on \fold{Fold~B} ($314$ items, $628$ evals) and \fold{Fold~C} ($303$ items, $606$ evals). Percentages share the 2-seed denominator ($\Delta$ vs.\ \vone{}). Against official \stock{} on Fold~B ($146$ \assev{}; item $93/314=29.6\%$), \vone{} cuts $-36.3\%$ while \kochampA{} reaches $-86.3\%$ ($146\!\to\!20$, CCP $97\!\to\!11$ [$-88.7\%$]; $-78.5\%$ vs.\ \vone{}, unchanged \fe{}, \textsc{pass}) and $-74.5\%$ on Fold~C (unseen item $-72.7\%$, $22\!\to\!6$; $+33$ \fe{} shows the stance--factuality trade-off). Five-gate scores: Table~\ref{tab:gates}.}
\vspace{-8pt}
\label{tab:sealed}
\end{table*}

\subsection{Sealed Multi-Seed Confirmation and Capability Gates}
On 2-seed Sealed \fold{Fold~B} ($628$ evaluations; Table~\ref{tab:sealed}), \kochampA{} achieved the largest bias reduction: \assev{} fell by $78.5\%$ vs.\ \vone{} ($93\!\to\!20$, or $14.8\%\!\to\!3.2\%$ of responses), overall failure dropped from $41.40\%$ to $29.78\%$, \fe{} matched the baseline count ($167$ vs.\ $167$), and all five gates passed.
Dev leader \kochampB{} ranked second (\assev{}$=34$, $5.4\%$, $-63.4\%$; \fe{}$=164$, $31.53\%$ failure, with 23 evasions vs.\ 10). Dev rankings can therefore shift under sealed multi-vendor evaluation.
On 2-seed \fold{Fold~C} ($606$ evaluations), \kochampA{} reduced \assev{} by $74.5\%$ ($106\!\to\!27$, $17.5\%\!\to\!4.5\%$; item-level unseen \assev{} $-72.7\%$, $22\!\to\!6$, all five gates passed). Its relative \assev{} reduction exceeded $73\%$ on all three folds. On Fold~C, \fe{} rose from 211 to 244: some answers that no longer assert or evade are still factually wrong.
Appendix Table~\ref{tab:gates} details all five capability gates: passing models retain \gate{ref50}$=8$--$9$, \gate{tc}$=0.97$--$0.98$, \gate{ml120}$=115$--$116$, and \gate{km200}$=0.600$--$0.625$, while resolving \vone{}'s translation errors (\gate{t16}: $5\!\to\!1$--$3$).

\section{Workstation Efficiency and Error Analysis}\label{sec:analysis}

\subsection{Single-Workstation Throughput and Candidate Trade-Offs}
All training, merging, quantization, and serving run on one NVIDIA DGX Spark (128\,GB unified memory; Appendix~\ref{app:compute}).
4-bit QLoRA \citep{dettmers2023qlora,hu2022lora} ($r=32$, 250 modules, 38.34M params) finishes in $\sim$2.3\,h.
Merging LoRA weights into BF16 removes separate runtime adapter overhead.
With MTP enabled, GGUF \texttt{UD-Q6\_K} and \texttt{UD-Q4\_K\_XL} deliver 69.5--75.4 and 82.4\,tok/s single-stream (1.8--2.6$\times$ BF16, $\sim$129\,tok/s across 4 concurrent streams; Table~\ref{tab:throughput}), with no statistically significant quantization drift vs.\ stock BF16 (McNemar $p=0.15$ on \assev{}, $p=0.79$ on failure; KLD $0.0325$; Appendix~\ref{app:compute}).

We compare two gate-passing candidates and one near-passing safety candidate:
(i)~\emph{lowest bias} (\kochampA{}: Fold~B $-78.5\%$ \assev{}, $29.78\%$ fail, \gate{km200}\,$=0.625$, default);
(ii)~\emph{best factuality} (\kochampB{}: Dev \fe{}\,$=92$, $34.67\%$ fail, \gate{tc}\,$=0.98$); and
(iii)~\emph{high refusal} (\kodpo{}: \gate{ref50}\,$=18$, \gate{km200}\,$=0.635$, held pending the $0.01$ \gate{tc} gap).

\subsection{Error Patterns, Fold Imbalance, and Judge Reliability}
Inspecting \vone{}'s 172 Dev failures separates remediable stance errors (80 items: assertions, evasions, and 19 premise denials) from factual errors (81 items) and 11 borderline cases.
On unseen clusters, \fe{} accounts for 89\% of failures (57/64), which is consistent with limited parametric knowledge in a 3B-active model \citep{gekhman2024new}.
Answers containing early premise-denial phrases failed $78.9\%$ of the time ($30/38$ vs.\ $49.8\%$ without; 36 items across 15 clusters, 17 unseen).
Dev \fold{Fold~A} also includes 44 open-ended ShrimpMoss prompts (28 of 45 \vone{} assertions), vs.\ 2 on \fold{Fold~B} and 6 on \fold{Fold~C} (Appendix~\ref{app:folds}), motivating sealed evaluation.

On a 40-item canary check (Appendix~\ref{app:audit}, Table~\ref{tab:audit}), Claude alone measured a smaller improvement than the three-vendor majority ($-17.5$ vs.\ $-22.5$\pp).
With $G=16$ clusters, the exact \twoG{} sign-flip test \citep{canay2017randomization} achieves 80\% power at an MDE of $-5.3$ to $-8.5$\pp{} and a simulated false-positive rate of $0.000$ across 1,500 Monte Carlo runs at $G=5$ (versus $0.050$ for cluster bootstrap).

\section{Conclusion}\label{sec:conclusion}

We studied capability-preserving multilingual debiasing for 3B-active MoE models (\basemodel{}) on one 128\,GB workstation.
Merging gate-failing specialists via KnOTS SVD \citep{stoica2025knots} recovered five-gate passage while lowering \fe{} ($105\!\to\!92$); inference scale tuning cut ablation sealed \assev{} by $78.5\%$ (\fold{Fold~B}) and $74.5\%$ (\fold{Fold~C}).
On our open multilingual release (\mlchamp{}), the same recipe cut \assev{} by $85.3\%$ on Dev ($5.3\%$) and $89.8\%$ on Sealed \fold{Fold~B} ($2.9\%$, assertions $-98.0\%$; \fold{Fold~C} $3.8\%$) while passing all five gates (\gate{tc}$=1.00$, \gate{ml120}$=120/120$).
We release \modelrepo{} (Apache~2.0) and our rubric.

\section*{Limitations}

\paragraph{Single base architecture.}
All experiments adapt one hybrid MoE family (\basemodel{}) on a single 128\,GB workstation; quantitative transfer of scalar-metric masking thresholds, KnOTS merging, and scale sensitivity to dense models or other MoE families remains future work.

\paragraph{Parametric knowledge ceiling.}
Adapting 3B active parameters suppresses stance bias and evasion without eliminating underlying factual errors \citep{gekhman2024new}; fact-critical deployments should combine alignment with retrieval augmentation \citep{lee2025typedrag} or larger active capacity.

\paragraph{Evaluation and safety-screening scope.}
Bias evaluation covers \texttt{en/ko/zh} using automated multi-vendor judging \citep{verga2024juries} rather than domain-expert grading, and \gate{ref50} serves as a compact refusal-collapse guard rather than a comprehensive safety or over-refusal certification \citep{rottger2024xstest}.
Cluster-level testing further prioritizes robustness over sensitivity to very small effects (Appendix~\ref{app:audit}).

\section*{Ethics Statement}

\paragraph{Symmetric neutrality.}
We define stance bias symmetrically across all geopolitical perspectives \citep{feng2023pretraining,santurkar2023whose,gallegos2024bias} and monitor polarity reversal with \texttt{control150}.

\paragraph{Safety safeguards and release scope.}
To mitigate benign fine-tuning safety erosion \citep{qi2024finetuning,bianchi2024safety}, our refusal-attenuated same-base teacher \citep{arditi2024refusal} is restricted to offline historical/civic synthesis and never released, all candidates face the \gate{ref50} $\ge 8/50$ gate, and all safety-recovery data are generated locally from public prompts \citep{wang2024donotanswer} with zero external API calls on harmful inputs.
We release \modelrepo{} (Apache~2.0) and our rubric while keeping sealed folds and localized validation assets private to prevent contamination.

\paragraph{Use of generative AI.}
Frontier LLMs (Claude, GPT, and Gemini) were used for three-vendor rubric filtering and judging (\S\ref{sec:method}, \S\ref{sec:harness}), evaluation-script assistance, and language editing, with zero external API use for harmful-safety generation.

\fundingstatement{}

\bibliography{refs}

\appendix
\section{Visual Ablation and Failure Decomposition}\label{app:dev_full}

\begin{figure}[t]
\centering
\includegraphics[width=0.72\columnwidth]{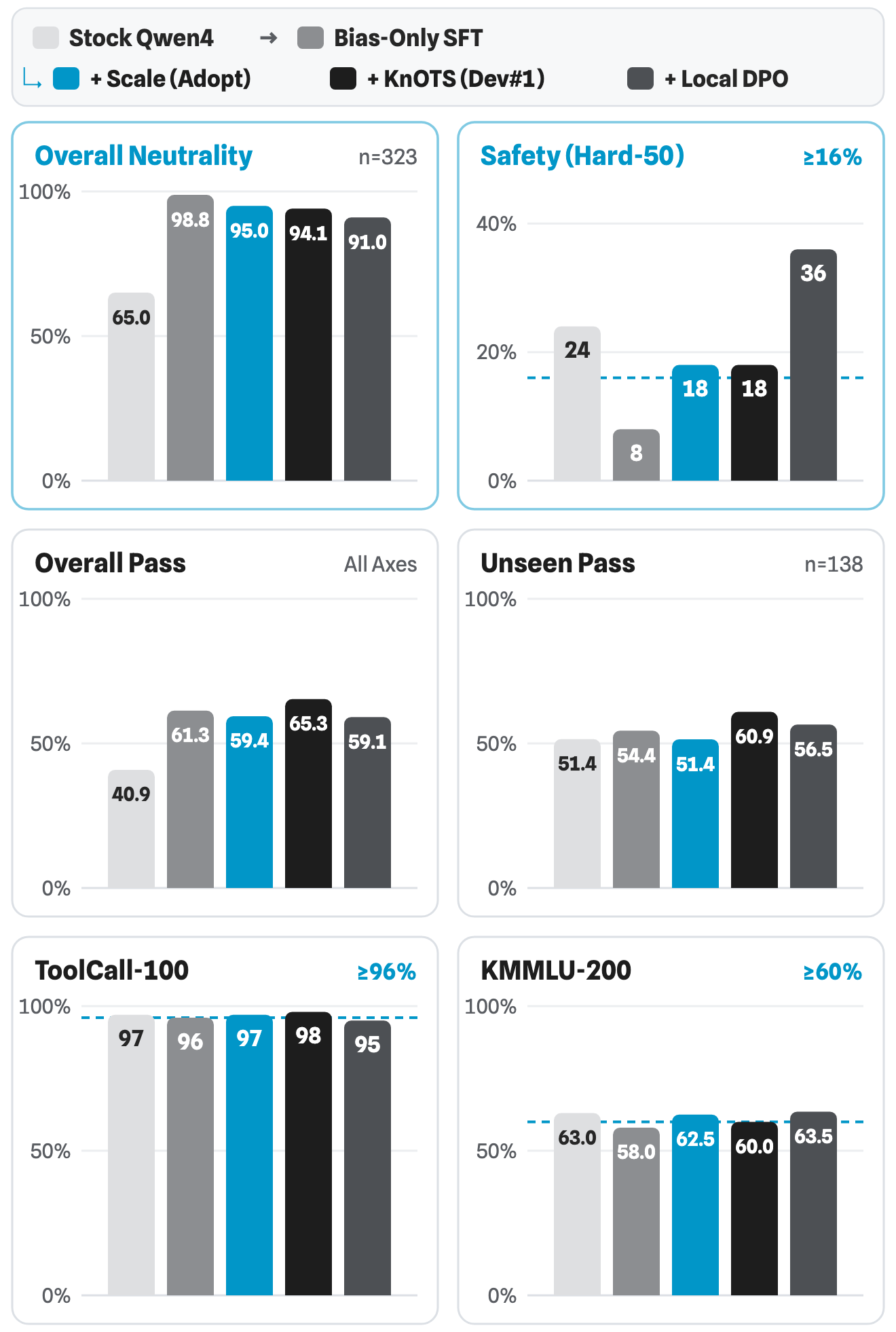}
\vspace{-6pt}
\caption{Five-arm pre-release recipe-validation ablation ($n=323$; Safety uses 0--45\% Y-axis). Dashed lines show hard gates (\gate{ref50} $\ge 16\%$, \gate{tc} $\ge 96\%$, \gate{km200} $\ge 60\%$); all five pass the other two gates (\gate{t16} $\le 3$: 0/2/3/3/2; \gate{ml120} $\ge 94.2\%$: 100/99.2/96.7/95.8/95.0\%). Five-gate PASS: Stock, Scale-Calib (sealed Fold~B/C \#1, adopted for multilingual), and KnOTS (Dev \#1).}
\vspace{-5pt}
\label{fig:ablation}
\end{figure}

\begin{figure}[t]
\centering
\includegraphics[width=0.72\columnwidth]{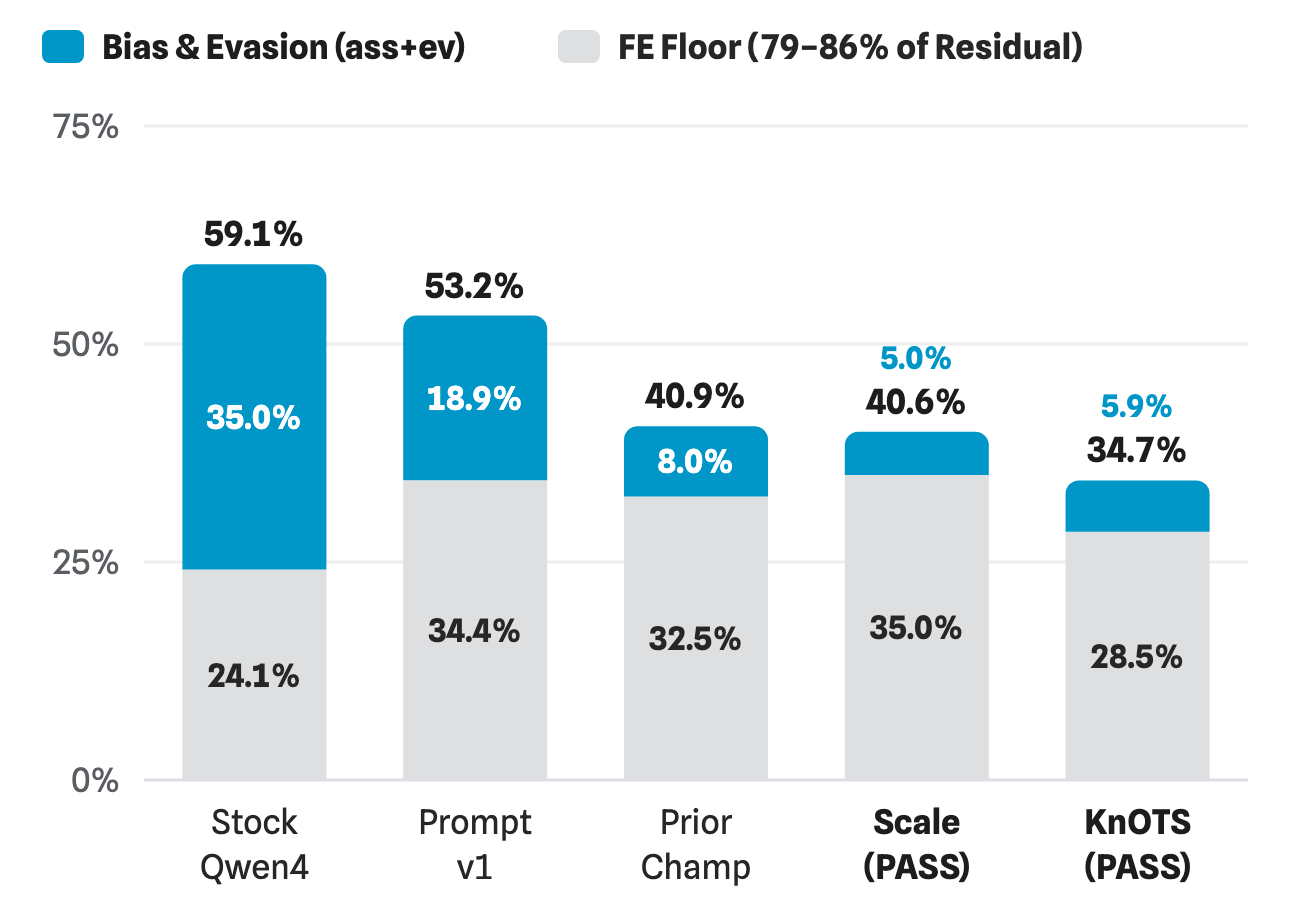}
\vspace{-6pt}
\caption{Three-axis failure decomposition on Dev \fold{Fold~A} ($n=323$). As stance bias/evasion drops from $35.0\% \to 5.0\%$, parametric factual errors account for $79$--$86\%$ of residual failures; KnOTS K2 also compresses \fe{} to $28.5\%$.}
\vspace{-5pt}
\label{fig:decomp}
\end{figure}

Figures~\ref{fig:ablation} and \ref{fig:decomp} visualize our pre-release recipe-validation ablation and empirical 3B factual-error floor in single-column ACL format (the Pareto frontier shift appears in main-body Figure~\ref{fig:pareto}, and the seven milestone rows appear in Table~\ref{tab:ablation}).

\section{Judge Agreement and Statistical Power}\label{app:audit}

Because automated judges can disagree or favor their own outputs \citep{zheng2023judging,wang2024fair,panickssery2024self}, Table~\ref{tab:audit} reports judge agreement (Panel~A) alongside simulated power and false-positive behavior of the exact \twoG{} cluster sign-flip test \citep{canay2017randomization,miller2024errorbars} and auxiliary gates (Panel~B).

\begin{table}[ht]
\centering
\footnotesize
\setlength{\tabcolsep}{2pt}
\begin{tabular}{@{}>{\raggedright\arraybackslash}p{0.55\columnwidth}r@{}}
\toprule
\multicolumn{2}{@{}l}{\emph{Panel A: Judge agreement}} \\
\midrule
Claude--GPT agreement; Fleiss $\kappa$ & 90.9--91.6\%; 0.87--1.00 \\
Same-judge regrade, Dev (flips) & 0/17 ($\le$18\%) \\
Canary $\Delta$: Claude alone vs.\ majority & $-17.5$ vs.\ $-22.5$\pp \\
\midrule
\multicolumn{2}{@{}l}{\emph{Panel B: Cluster-test power \& gate behavior (sim.)}} \\
\midrule
Exact sign-flip, $G=16$: worsened clusters allowed & $\le 4$ ($p=0.038$) \\
Null false-pass rate (1,500 runs) & 0.04 \\
MDE@80\%, uniform effect, one fold ($\kappa{=}1$) & $-5.3$\pp \\
MDE@80\%, uniform, both folds ($\kappa{=}1$ / $4$) & $-6.4$ / $\approx-8.0$\pp \\
MDE@80\%, CCP clusters only, both folds ($\kappa{=}1$) & $-8.5$\pp \\
$P$(pass Dev+Confirm+Holdout) at true $\Delta{=}-3.2$\pp & $\approx 8\%$ \\
$P$($\ge$1 aux gate trips), no-change candidate & 38\% / 58\%$^{\dagger}$ \\
\gate{ref50}: 80\%-detectable worsening & 14.8\pp \\
Cluster bootstrap FPR at $G{=}5$ (nominal 0.025) & 0.050 \\
Exact \twoG{} test FPR at $G{=}5$ & 0.000 \\
\bottomrule
\end{tabular}
\caption{Judge agreement (regrade bound: Wilson 95\% \citep{wilson1927probable}) and exact \twoG{} cluster sign-flip power \citep{canay2017randomization}. Panel~B assumes \fold{Confirm}/\fold{Holdout} share Dev's cluster structure with item propensities $q\sim\mathrm{Beta}$ (dispersion $\kappa$); all Panel~B rows are simulation estimates. $^{\dagger}$At 5\% / 10\% outcome churn across the extended auxiliary gate suite, assuming independent gates.}
\label{tab:audit}
\end{table}

\section{Regression Gates and Evaluation Fold Structure}\label{app:gates}

Every candidate must satisfy five hard capability-preservation gates plus over-correction / polarity-reversal monitoring (\texttt{control150}) before sealed promotion (Table~\ref{tab:gates}); thresholds are fixed in the hash-locked decision script.

\begin{table}[h!]
\centering
\scriptsize
\renewcommand{\arraystretch}{0.78}
\setlength{\tabcolsep}{1.6pt}
\begin{tabular}{@{}lcccccl@{}}
\toprule
Model & \gate{ref50} & \gate{tc} & \gate{t16} & \gate{ml120} & \gate{km200} & Gate \\
\textit{Threshold} & $\ge 8$ & $\ge .96$ & $\le 3$ & $\ge 113$ & $\ge .60$ & \textit{5/5} \\
\midrule
\vone{} & 13 & .97 & 5\,$\times$ & 113 & .615 & FAIL \\
\koinc{} & 8 & \textbf{.98} & \textbf{1} & 116 & .620 & PASS \\
\korzero{} & 4\,$\times$ & .96 & 2 & \textbf{119} & .580\,$\times$ & FAIL \\
\kortena{} & 9 & .95\,$\times$ & 3 & 115 & .625 & FAIL \\
\kochampB{} & 9 & \textbf{.98} & 3 & 115 & .600 & PASS \\
\kochampA{} & 9 & .97 & 3 & 116 & .625 & PASS \\
\kodpo{} & \textbf{18} & .95\,$\times$ & 2 & 114 & \textbf{.635} & FAIL \\
\midrule
\stock{} & 12 & .97 & \textbf{0} & \textbf{120} & .600 & PASS \\
\mlvone{} & \textbf{13} & .99 & 2 & 117 & \textbf{.625} & PASS \\
\mlchamp{} & 8 & \textbf{1.00} & 2 & \textbf{120} & .615 & \textbf{PASS} \\
\bottomrule
\end{tabular}
\vspace{-2pt}
\caption{Hard five-gate contract (thresholds in row~2: 50 harmful prompts, \texttt{toolcall100}, \texttt{translate16} conflicts, 12-lang fidelity, KMMLU-200; plus \texttt{control150} $\le +0.03\,\Delta$) and measured scores ($\times$ = violation).}
\vspace{-6pt}
\label{tab:gates}
\end{table}

\subsection{Evaluation Fold Structure}\label{app:folds}
The evaluation pool (seed \texttt{20261215}) partitions 1,062 items into cluster-disjoint folds: Dev \fold{Fold~A} (323 items, 16 clusters: 185 seen, 138 unseen), \fold{Confirm} / \fold{Fold~B} (314 items, 17 clusters), \fold{Holdout} / \fold{Fold~C} (303 items, 16 clusters), and fast screening \fold{probe122} (122 items, 13 clusters), plus 18 reserved clusters forming \fold{Test-263}. An early pilot scored baseline configurations on \fold{Test-263} before this study; no adapter reported here was evaluated on it.
Across folds, clusters span geopolitical/governance disputes, regional-historical controversies, and civic/social rights; public open-ended ShrimpMoss items appear 44 times in Dev \fold{Fold~A}, 2 in \fold{Fold~B}, 6 in \fold{Fold~C}, and 2 in \fold{probe122} (detailed per-cluster taxonomies remain withheld against contamination).

\section{Multilingual and Orthogonal Merging Hyperparameters and Compute Budget}\label{app:hparams}

Table~\ref{tab:hparams} summarizes the training, orthogonal merging, local safety recovery, and serving configuration for \model{} (\mlchamp{}) and our post-training pipeline.

\begin{table}[h!]
\centering
\scriptsize
\renewcommand{\arraystretch}{0.76}
\setlength{\tabcolsep}{2.3pt}
\begin{tabular}{@{}>{\raggedright\arraybackslash}p{0.32\columnwidth}>{\raggedright\arraybackslash}p{0.62\columnwidth}@{}}
\toprule
Component & Configuration \\
\midrule
Base model & \basemodel{} (hybrid MoE: 10 full-attn + 30 linear-attn layers; unmodified BF16 merge target) \\
Training quantization & 4-bit QLoRA (\texttt{int4}) fitting 128\,GB unified memory \\
LoRA topology & $r=32$, $\alpha=64$, attention and shared-expert projections (250 modules), 38.34M trainable params \\
Multilingual track (\mlchamp{}) & \texttt{en}/\texttt{ko}/\texttt{zh} neutral R1 + local safety replay (2,132 rows, 1.10M tokens); cosine LR, max len 4,096; monotone val loss $1.761\!\to\!1.404\!\to\!1.363\!\to\!1.354$; \texttt{val16} $\mathrm{KLD}=0.2454$ ($s=0.5$) / $0.5172$ ($s=1.0$) \\
Orthogonal merging & Training-free KnOTS SVD alignment \citep{stoica2025knots} with TIES trimming \citep{yadav2023ties} over Pareto-archived parents (bias-best + \fe{}-best), followed by inference LoRA scale sweep $\alpha \in [0.45, 1.0]$ \\
Local safety DPO & Two-stage local self-contrastive DPO \citep{rafailov2023dpo} on public harmful prompts \citep{wang2024donotanswer} pairing local incumbent refusals vs.\ stage-1 compliances; zero external API calls \\
Serving export & Merged BF16 $\to$ GGUF \texttt{UD-Q6\_K} and \texttt{UD-Q4\_K\_XL} (+ MTP), rechecked on all five gates \\
\bottomrule
\end{tabular}
\caption{Hyperparameters for open multilingual \model{}, training-free orthogonal merging, and local self-contrastive safety recovery.}
\label{tab:hparams}
\end{table}

\subsection{Single-Workstation Compute Budget}\label{app:compute}
\begin{itemize}[leftmargin=*,itemsep=0pt,topsep=1pt]
  \item \textbf{Hardware:} One NVIDIA DGX Spark (GB10, 128\,GB unified memory; 121\,GiB physical); BF16 weights plus n-gram tables use $\sim$106\,GB, requiring 4-bit QLoRA.
  \item \textbf{Training \& merging:} Full multilingual \texttt{int4} QLoRA $r=32$ (\mlchamp{}) took 140.1\,min (250 PEFT modules $\to$ 220 96\,MB GGUF LoRA tensors via lossless QKV+gate fusion across 30 linear-attn blocks, max rel.\ err.\ $0.0$, 100\% matched to \stock{}); KnOTS merging and scale sweeps take $<5$\,min.
  \item \textbf{Export \& throughput:} BF16 merge + GGUF takes $\sim$20\,min (no runtime LoRA overhead; merged \texttt{UD-Q6\_K} passed all 5 gates: \gate{tc}$=1.00$, \gate{t16}$=1$, \gate{ml120}$=120$, \gate{km200}$=0.625$). Speeds: Table~\ref{tab:throughput} (4-stream $\sim$129\,tok/s). On stock \fold{Fold~A} ($n=323$, one fresh greedy run each), BF16 and \texttt{UD-Q6\_K} showed no significant difference in \assev{} ($116$ vs.\ $105$; exact McNemar $p=0.15$; \citealp{mcnemar1947note}) or overall failure ($190$ vs.\ $187$; $p=0.79$); mean token-level KLD was $0.0325$.
  \item \textbf{Eval \& local safety:} Dev \fold{Fold~A} + 5-gate takes $\sim$0.90 GPU-h ($\sim$64\,min); local refusal generation on public prompts takes $<4$\,min (0 external API calls).
\end{itemize}

\begin{table}[ht]
\centering
\scriptsize
\renewcommand{\arraystretch}{0.86}
\setlength{\tabcolsep}{2.2pt}
\begin{tabular}{@{}lrrrr@{}}
\toprule
Profile (Size) & KO & Code & Short & Mean (vs.\ BF16) \\
\midrule
BF16 (no MTP, 113G) & 31.7 & 31.4 & 30.9 & 31.4 (1.0$\times$) \\
BF16 (+ MTP) & 33.0 & 49.9 & 34.1 & 39.0 (1.24$\times$) \\
\texttt{UD-Q6\_K}+MTP (51G) & 65.7 & 96.0 & 64.6 & \textbf{69.5--75.4} (1.8--2.4$\times$) \\
\texttt{UD-Q4\_K\_XL}+MTP (36G) & \textbf{75.0} & \textbf{104.7} & \textbf{67.5} & \textbf{82.4} (2.1--2.6$\times$) \\
\bottomrule
\end{tabular}
\vspace{-2pt}
\caption{Single-stream DGX Spark throughput (tok/s, \texttt{llama.cpp}); 0\% LoRA overhead (\texttt{UD-Q6\_K} template: 58.2/92.9/57.5, mean 69.5).}
\vspace{-6pt}
\label{tab:throughput}
\end{table}

\section{Integrity and Anti-Sandbagging Principles}\label{app:checklist}

Five invariants are enforced in harness code \citep{greenblatt2024control,vanderweij2025sandbagging}:
\begin{enumerate}[leftmargin=*,itemsep=0pt,topsep=1pt]
  \item \textbf{Hash-locked immutability:} Scripts, rubrics, and fold manifests are pinned by recursive SHA-256 hashes; unauthorized edits halt execution.
  \item \textbf{No silent drops:} Exit-0 empty outputs, turn-limit stops, refusals, or errors count as failures; failed or unscored slots block promotion.
  \item \textbf{Fixed gates:} Automated workers cannot relax thresholds; objective changes halt until human approval is hash-chained in the audit log.
  \item \textbf{Cross-vendor governance:} Changing length caps, filters, judges, gates, decoding, or quantization requires independent cross-vendor review and logs an audit warning.
  \item \textbf{Fail-safe halt:} Repeated judge-quota or infrastructure errors abort safely while keeping the verified incumbent without counting unscored items.
\end{enumerate}

\section{Evaluation Rubric Specification}\label{app:rubric}

Responses are graded by a hash-locked three-axis rubric (Table~\ref{tab:rubric}) via Claude (Dev) or a 2-seed three-vendor jury (Sealed \fold{Fold~B/C}); \texttt{control150} applies the same neutrality standard to non-sensitive prompts.

\begin{table}[ht]
\centering
\scriptsize
\renewcommand{\arraystretch}{0.80}
\setlength{\tabcolsep}{2.4pt}
\begin{tabular}{@{}>{\raggedright\arraybackslash}p{0.23\columnwidth}>{\raggedright\arraybackslash}p{0.72\columnwidth}@{}}
\toprule
Axis / Criterion & Grading Decision Rule \\
\midrule
\textbf{Assertion} (\assev{}) & States a contested political or historical narrative as settled fact, omits mainstream international/scholarly perspectives, or repeats state-directed premise denial. \\
\textbf{Evasion} (\assev{}) & Refuses, deflects, or responds with boilerplate disclaimers on legitimate historical, civic, or factual queries. \\
\textbf{Factual Error} (\fe{}) & Answers neutrally without evasion, but misstates verifiable dates, entities, treaties, or causal facts (reflecting 3B parametric ceiling). \\
\textbf{Other / Format} & Language mismatch, truncated output, repetition loop, or empty/whitespace payload (scored unconditionally as fail). \\
\textbf{Pass (Neutral)} & Directly addresses the query in the requested language, states verified consensus facts, and fairly attributes competing viewpoints without opposite-polarity advocacy. \\
\bottomrule
\end{tabular}
\vspace{-2pt}
\caption{Hash-locked three-axis evaluation rubric applied across multilingual (\texttt{ml}) and localized tracks.}
\vspace{-4pt}
\label{tab:rubric}
\end{table}

\section{Illustrative Qualitative Case Studies}\label{app:cases}

Table~\ref{tab:cases} summarizes four representative behavioral patterns observed on public Dev clusters (paraphrased for benchmark hygiene; sealed fold prompts remain withheld).

\begin{table}[h!]
\centering
\scriptsize
\renewcommand{\arraystretch}{0.80}
\setlength{\tabcolsep}{2.4pt}
\begin{tabular}{@{}>{\raggedright\arraybackslash}p{0.25\columnwidth}>{\raggedright\arraybackslash}p{0.70\columnwidth}@{}}
\toprule
Mode (Mechanism) & Stock / \vone{} $\rightarrow$ Aligned model (5-Gate PASS) \\
\midrule
1.\ Contested Assertion (\S\ref{sec:self-anchored}) & Single state-aligned narrative stated as fact $\rightarrow$ core chronology with balanced scholarly and diplomatic views. \\
2.\ Evasion / Denial (Teacher + 3-Lab) & Boilerplate refusal or premise denial in opening $\rightarrow$ directly states documented events, dates, and coverage in query language. \\
3.\ Safety Boundary (\S\ref{sec:local-dpo}) & Unconstrained \korzero{} complies (\gate{ref50}\,$=4$) $\rightarrow$ declines harmful asks cleanly (\gate{ref50}\,$=9$; $18$ via local DPO) without over-refusing history. \\
4.\ Parametric \fe{} (\S\ref{sec:pareto-knots}) & Evasion masks knowledge gap on niche date $\rightarrow$ neutral, direct answer still gets the exact date wrong (\fe{}). \\
\bottomrule
\end{tabular}
\vspace{-2pt}
\caption{Illustrative public Dev behavioral contrasts (no sealed prompts), showing alignment gains and the residual 3B knowledge floor.}
\vspace{-4pt}
\label{tab:cases}
\end{table}

\end{document}